\documentclass[letterpaper]{article} 
\usepackage{aaai2027}  
\usepackage[hyphens]{url}  
\usepackage{graphicx} 
\usepackage{natbib}  
\usepackage{caption} 
\usepackage{algorithm}
\usepackage{algorithmic}

\usepackage{newfloat}
\usepackage{listings}
\DeclareCaptionStyle{ruled}{labelfont=normalfont,labelsep=colon,strut=off} 
\floatstyle{ruled}
\newfloat{listing}{tb}{lst}{}
\floatname{listing}{Listing}

\usepackage{booktabs}
\usepackage{multirow}
\usepackage{amsmath}
\usepackage{amssymb}
\usepackage{bm}

\title{Uncertainty-Aware Heterogeneous Graph Learning for Spatial Transcriptomics Prediction from Histology}
\author{
    Bai Sun\textsuperscript{\rm 1},
    Jingkun Yu\textsuperscript{\rm 2},
    Haoyang Li\textsuperscript{\rm 1}\corresponding
}
\affiliations{
    \textsuperscript{\rm 1}Westlake University\\
    \textsuperscript{\rm 2}SWJTU-Leeds Joint School, Southwest Jiaotong University\\
    lihy@westlake.edu.cn
}

\begin{document}

\maketitle

\begin{abstract}
Spatial transcriptomics (ST) provides profound insights into the tissue microenvironment by profiling gene expression with spatial context. Predicting ST from routine H\&E-stained images offers a highly scalable and cost-effective alternative. However, current slide-based prediction models face critical bottlenecks: they predominantly rely on homogeneous graphs that capture local physical proximity only, failing to model the multi-faceted interactions within tissue microenvironments (e.g., morphologically similar but spatially distant regions). Furthermore, without explicit regularization to preserve gene co-expression dependencies, their predictions are susceptible to spatial noise, and the lack of predictive uncertainty quantification limits their reliability for clinical use.To address these challenges, we propose HeteroST, a unified heterogeneous graph framework for spatial omics prediction. HeteroST constructs a heterogeneous graph that integrates spatial adjacency with long-range morphological similarity, explicitly modeling structural and functional dependencies across the tissue. We further introduce Masked Gene Modeling (MGM) as a self-supervised regularizer that preserves spatial co-expression dependencies, and optimize a Gaussian likelihood objective, enabling accurate molecular predictions alongside interpretable aleatoric uncertainty maps. Extensive experiments show that HeteroST achieves state-of-the-art performance, outperforming the strongest competing methods by 12.8\% and 5.3\% in average PCC on the high resolution Visium HD and cell-level Xenium benchmarks, respectively (up to 18.8\% on individual datasets), while also generalizing to spatial metabolomics and proteomics. The resulting uncertainty maps highlight chaotic biological microenvironments such as tumor edges, offering a practical confidence signal for downstream interpretation.
\end{abstract}

\begin{links}
    \link{Code}{https://anonymous.4open.science/r/HST-5E6D}
\end{links}

\section{Introduction}
Spatial transcriptomics (ST) has emerged as a transformative technology that bridges genome-wide spatial gene expression profiling with tissue morphology, offering critical insights into cellular interactions and the tumor microenvironment \cite{staahl2016visualization}. However, the widespread clinical adoption of ST is currently constrained by prohibitive experimental costs, specialized instrumentation requirements, and limited throughput \cite{zhu2025asign}. Consequently, predicting spatially resolved gene expression directly from routine hematoxylin and eosin (H\&E)-stained whole-slide images (WSIs) has garnered significant attention \cite{weng2026hifusion}. As the universal gold standard in clinical oncology, H\&E staining is highly scalable and cost-effective, providing an ideal medium for large-scale spatial omics inference \cite{he2020integrating,niu2025ph2st}.

Early histology-to-transcriptomics methods formulated the task as independent, spot-wise predictions. To better capture the highly orchestrated tissue ecosystem, recent methods expand the focused region from spot to slide to gather context-aware information \cite{wang2025benchmarking}. These approaches generally fall into two categories: discriminative spatial models (e.g., MERGE \cite{ganguly2025merge}, GHIST \cite{fu2025spatial}) and histology-conditioned generative models (e.g., STFlow \cite{huang2025scalable}, Stem \cite{zhu2025diffusion}). Discriminative models leverage Graph Neural Networks (GNNs) or attention mechanisms to aggregate spatial neighborhoods, mitigating the limitations of isolated spot predictions \cite{pang2021leveraging}. Conversely, generative models employ diffusion or flow matching to approximate the conditional distribution of gene expression \cite{lipman2022flow}, alleviating the over-smoothing artifacts inherent in deterministic regression \cite{si2026flag}.

Despite these advances, modeling the complex mapping from histology to spatial gene expression remains challenging. Current paradigms face three fundamental limitations that hinder their biological fidelity and clinical reliability.
First, \textbf{semantic entanglement and coarse spatial topologies}: while recent models attempt to capture macro-architectures beyond local proximity (e.g., using hierarchical clustering or fully connected attention), they introduce structural bottlenecks. By forcing long-range communication through lossy cluster centroids or homogenizing all connections into a single edge type, they fail to disentangle local spatial proximity from global phenotypic similarity at a fine-grained, spot-to-spot resolution.
Second, \textbf{lack of explicit gene dependency regularization}: predicting high-dimensional expression from H\&E is inherently noisy due to the modality gap. Without explicit contextual regularization, existing models struggle to preserve intrinsic gene-gene dependencies across thousands of genes, making them susceptible to spatial noise and occasionally yielding biologically inconsistent predictions.
Third, \textbf{predictive instability and lack of uncertainty quantification}: while generative frameworks offer diverse expression sampling, their stochastic nature can lead to unstable point estimates. Across both paradigms, models typically produce deterministic outputs or empirical samples without calibrated uncertainty metrics. In clinical diagnostics, quantifying predictive confidence is essential to prevent false-positive interpretations.

To address these challenges, we propose HeteroST, a heterogeneous graph framework for reliable spatial omics prediction. HeteroST constructs a fine-grained graph that explicitly decouples local spatial adjacency from long-range morphological similarity. To bridge the visual-molecular modality gap and preserve gene co-expression patterns, we introduce Masked Gene Modeling (MGM) as a self-supervised contextual regularizer. Finally, shifting away from deterministic regression, we formulate the prediction objective as a variance-attenuated Gaussian likelihood, which yields accurate molecular profiles together with aleatoric uncertainty maps that track empirical prediction errors.

Extensive experiments show that HeteroST achieves state-of-the-art performance across diverse spatial resolutions and sequencing platforms (e.g., Visium, Visium HD, and Xenium). On the high resolution benchmarks where existing methods degrade most, HeteroST improves average PCC over the best-performing baseline by 12.8\% on Visium HD and 5.3\% on Xenium, with gains reaching 18.8\% on individual datasets (e.g., Visium HD Ovary). Furthermore, the unified architecture generalizes to spatial multi-omics
(metabolomics and proteomics), achieving the best accuracy on both modalities
where transcriptomic-specific baselines degrade substantially. Its uncertainty
estimates are predictive of empirical errors: discarding the 20\% most
uncertain predictions reduces the mean absolute error of retained ones by
24.8\%, and the resulting uncertainty maps highlight highly chaotic biological
regions such as tumor edges.
Our key contributions are summarized as follows:
\begin{itemize}
\item \textbf{Relation-Aware Heterogeneous Topology:} We propose a fine-grained graph topology that explicitly disentangles physical proximity from morphological similarity. Empowered by relation-aware message passing, this architecture captures complex tissue macro-architectures without semantic blurring.
\item \textbf{Self-Supervised Gene Dependency Regularization:} We introduce Masked Gene Modeling (MGM) into spatial omics prediction. By enforcing intra-graph reconstruction, MGM preserves spatial co-expression dependencies and improves the model's robustness against visual noise.
\item \textbf{Uncertainty Quantification for Spatial Omics:} By optimizing a variance-attenuated Gaussian likelihood, HeteroST delivers accurate predictions alongside error-aware confidence maps, scaling across diverse spatial resolutions (e.g., Visium HD, Xenium) and modalities (spatial metabolomics and proteomics).
\end{itemize}

\begin{figure*}[h]
\centering
\includegraphics[width=\textwidth]{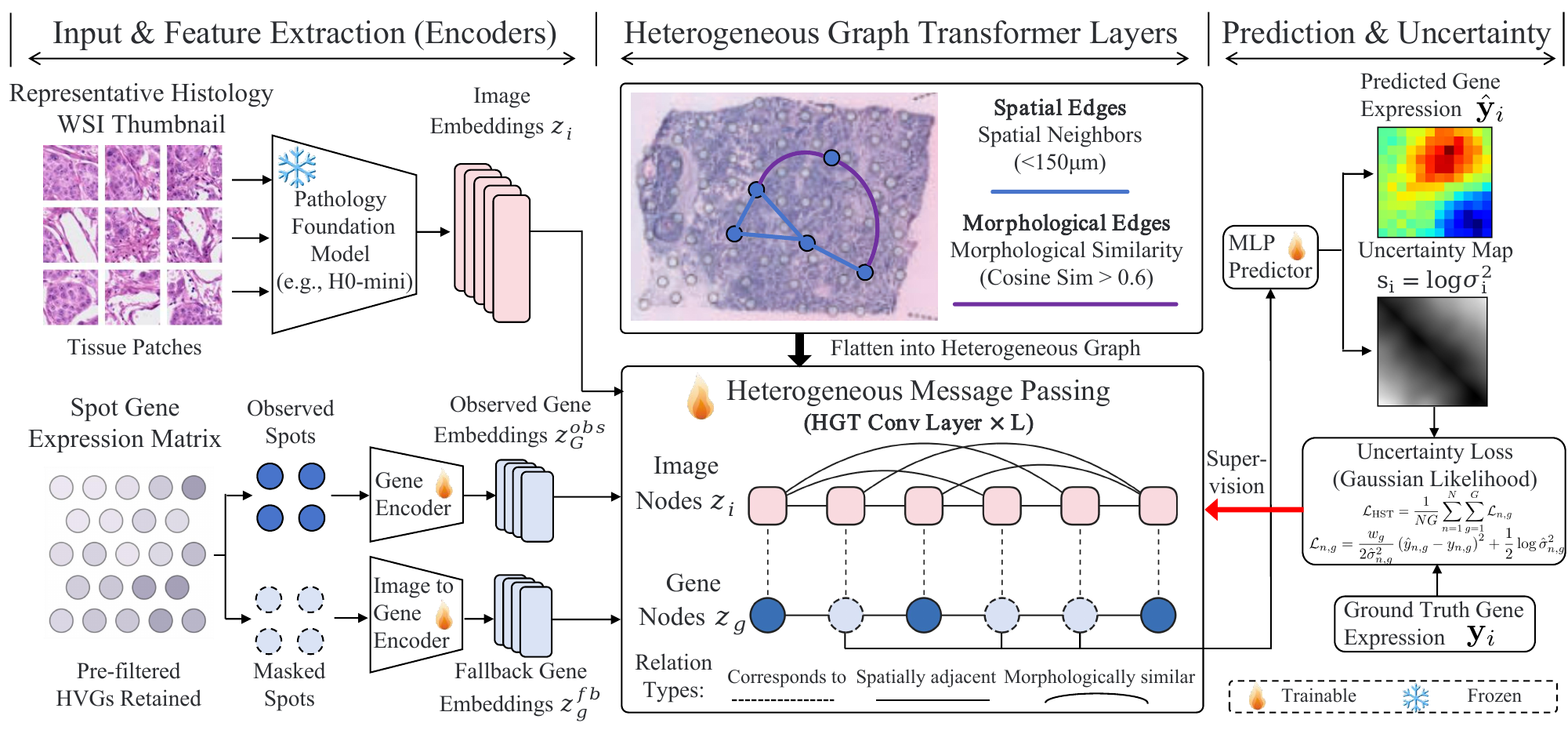}
\caption{Overview of HeteroST. The framework integrates three core components: (i) a tissue-aware heterogeneous graph that disentangles spatial adjacency from long-range morphological similarity; (ii) self-supervised gene-dependency regularization; and (iii) Gaussian likelihood-based prediction that jointly estimates expression mean and aleatoric uncertainty.}
\label{fig1}
\end{figure*}
\section{Related Work}

\subsection{Discriminative Spatial Prediction}

Recent discriminative approaches extend beyond isolated spot-wise prediction by incorporating spatial context. Early spot-wise predictors such as ST-Net \cite{he2020integrating} and HisToGene \cite{pang2021leveraging} have been systematically benchmarked and surpassed by slide-level methods \cite{wang2025benchmarking}; we therefore focus on recent competitive architectures. MERGE \cite{ganguly2025merge} constructs a hierarchical graph using spatial and feature-space clustering to enable long-range communication between tissue regions. NH$^2$ST \cite{qu2025spatially} applies dual-scale contrastive learning with cross-attention to align pathology and gene modalities. GHIST \cite{fu2025spatial} instead optimizes its image encoder end-to-end, predicting expression at single-cell resolution directly from histology. However, these architectures suffer from semantic entanglement. Hierarchical models (like MERGE) risk information bottlenecks at cluster centroids, losing fine-grained spot-to-spot interactions. Furthermore, they all process spatial context homogeneously, failing to differentiate local proximity from long-range morphological similarity during message passing, and produce deterministic outputs without uncertainty estimates.

\subsection{Generative Spatial Prediction}

Generative models formulate spatial gene prediction as conditional distribution modeling to address the over-smoothing issue of deterministic regression. Stem \cite{zhu2025diffusion} applies a conditional diffusion model to capture expression variations. STFlow \cite{huang2025scalable} models the joint distribution of spot-level expressions across a whole slide using flow matching and a zero-inflated negative binomial prior. FLAG \cite{si2026flag} addresses the optimization instability of graph diffusion in high-dimensional gene spaces by separating the process into a spatial graph encoder and a gene-level diffusion transformer, further aligning representations with a pretrained foundation model. HINGE \cite{fang2026adapting} adapts a single-cell foundation model into a conditional generator, maintaining gene dependencies through a masked diffusion objective. 

Despite synthesizing diverse expression patterns, these generative methods are limited by two main factors. (1) They lack an explicit self-supervised regularization within the tissue graph to capture localized gene dependencies, making them sensitive to spatial noise. (2) Their iterative sampling processes introduce stochasticity without providing calibrated uncertainty metrics, which are essential for reliable clinical interpretation.

\section{Method}
\textbf{Overview.} HeteroST infers high-dimensional spatial omics profiles from routine WSIs, jointly producing point estimates and per-spot uncertainty (Figure~\ref{fig1}). A frozen pathology foundation model first extracts visual embeddings per spot; each slide is then organized into a heterogeneous graph with typed edges for spatial adjacency and morphological similarity, refined by Heterogeneous Graph Transformer (HGT) layers; finally, the model is trained with a variance-attenuated Gaussian likelihood under a Masked Gene Modeling (MGM) curriculum, yielding expression estimates and error-aware aleatoric uncertainty maps.

\subsection{Problem Formulation}
Given a WSI and its corresponding spatial omics data, our goal is to learn a
mapping from tissue morphology to molecular profiles. Let
$\mathcal{D} = \{\mathbf{X}, \mathbf{C}, \mathbf{Y}\}$ denote the data of a
single slide, where $\mathbf{X} \in \mathbb{R}^{N \times H \times W \times 3}$
is the set of $N$ cropped image patches,
$\mathbf{C} \in \mathbb{R}^{N \times 2}$ their physical coordinates, and
$\mathbf{Y} \in \mathbb{R}^{N \times G}$ the ground-truth expression matrix for
$G$ genes.

\subsection{Feature Extraction}
\paragraph{Image Encoder.} We employ a pre-trained pathology foundation model,
H0-mini (Filiot et al. 2025), as the image backbone. For each spot patch $\mathbf{X}_i$ we extract
\begin{equation}
    \mathbf{z}_i = f_{img}(\mathbf{X}_i), \quad \mathbf{z}_i \in \mathbb{R}^{d}.
\end{equation}

\paragraph{Gene Encoders.} To support the masking strategy (MGM), we design two
projection pathways for the gene modality. For observed (unmasked) spots, the
expression vector $\mathbf{y}_i \in \mathbb{R}^{G}$ is mapped into the
biological feature space by an MLP $f_{gene}$, yielding
$\mathbf{z}_{g,i}^{obs} \in \mathbb{R}^{d}$. For masked spots, and for all spots at test time when $\mathbf{Y}$ is entirely
absent, an Image-to-Gene fallback encoder $f_{i \to g}$ projects the visual
embedding $\mathbf{z}_i$ into the same space, yielding $\mathbf{z}_{g,i}^{fb}$. This dynamic routing keeps gene-node features
complete regardless of the masking state.

\subsection{Tissue-Aware Heterogeneous Graph Construction}
Conventional methods model the WSI as a homogeneous proximity graph, neglecting
structurally similar but spatially distant regions. We instead construct one
heterogeneous graph $\mathcal{G} = (\mathcal{V}, \mathcal{E}, \mathcal{R})$
per slide to capture multi-faceted topological relationships.

\paragraph{Node Types.} The node set $\mathcal{V}$ comprises two types: image
nodes $V_{img} = \{\mathbf{z}_1, \dots, \mathbf{z}_N\}$ and gene nodes
$V_{gene} = \{\mathbf{z}_{g,1}, \dots, \mathbf{z}_{g,N}\}$.

\paragraph{Relation Types.} The edge set $\mathcal{E}$ is defined by six
relation types over the two node types: three on the image side, two on the
gene side, and one bidirectional relation bridging them.
\begin{itemize}
    \item \textbf{Corresponds to} ($\mathbf{z}_i \!\leftrightarrow\! \mathbf{z}_{g,i}$):
    bidirectional bipartite edges pairing each image node with its gene node
    (\emph{image}$\to$\emph{gene} and \emph{gene}$\to$\emph{image}), anchoring
    cross-modal exchange.
    \item \textbf{Spatially adjacent}: physical edges between spots within a
    radius $\tau_{spa}$, excluding self-loops:
    \begin{equation}
        \mathcal{E}_{spa} = \{ (i, j) \mid 0 < \|\mathbf{C}_i - \mathbf{C}_j\|_2 < \tau_{spa} \}.
    \end{equation}
    $\tau_{spa}$ is defined in physical units and scaled with the spatial
    resolution of each platform (e.g., $150\,\mu m$ for Visium-family data). These edges are instantiated on
    both node types (image$\to$image and
    gene$\to$gene); the gene-side spatial edges enable direct
    gene-to-gene message passing, providing the structural substrate through
    which MGM propagates local co-expression dependencies.
    \item \textbf{Morphologically similar}: each image node connects to its
    top-$k$ ($k{=}5$) most similar neighbors whose cosine similarity exceeds
    $\tau_{mor}$ ($0.6$), together with the reverse edges:
    \begin{equation}
        \begin{aligned}
            \mathcal{E}_{mor} &= \bigl\{ (i, j) \mid s_{ij} > \tau_{mor},\ j \in \mathcal{N}_k(i) \bigr\}, \\
            s_{ij} &= \cos(\bar{\mathbf{z}}_i, \bar{\mathbf{z}}_j),
        \end{aligned}
    \end{equation}
    where $\bar{\mathbf{z}}_i = \mathbf{z}_i / \|\mathbf{z}_i\|_2$ and
    $\mathcal{N}_k(i)$ denotes the $k$ most similar nodes to $i$.
    Morphological edges are built from the embeddings of the same image
    backbone used in each experiment (H0-mini by default), and on image nodes
    only, as morphology is inherently a visual attribute. The top-$k$
    truncation keeps the graph sparse and avoids materializing the full
    $\mathcal{O}(N^2)$ similarity matrix, keeping construction tractable for
    million-cell slides.
\end{itemize}

\subsection{Heterogeneous Message Passing}
To propagate information across this topology without semantic blurring, we
employ HGT layers \cite{hu2020heterogeneous}, which assign relation-specific
projections to each edge type. This design is essential because spatial
adjacency and morphological similarity encode distinct biological
cues---local microenvironments versus global tissue patterns---that a
homogeneous aggregator would conflate. With node features $\mathbf{h}_t^{(0)}$
initialized to the image and gene embeddings defined above
($\mathbf{z}_i$ and $\mathbf{z}_{g,i}$, respectively), each layer updates a
target node $t$ of type $\tau(t) \in \mathcal{T}$ through three coupled
operations: cross-modal message fusion, relation-aware message aggregation,
and relation-specific attention.

At each layer, the image- and gene-side messages destined for target $t$ are
first concatenated into a single cross-modal vector:
\begin{equation}
\mathbf{m}_t^{(l)} = \mathbf{m}_{t,\mathrm{img}}^{(l)} \,\Vert\, \mathbf{m}_{t,\mathrm{gene}}^{(l)}.
\end{equation}
The fused message is then projected by a target-type-specific weight matrix
$\mathbf{W}_{\tau(t)}$, passed through a nonlinearity $\sigma$, and added to
the residual state of $t$ before layer normalization:
\begin{equation}
\mathbf{h}_t^{(l+1)} = \mathrm{LN}\!\left( \mathbf{h}_t^{(l)} + \sigma\!\left( \mathbf{W}_{\tau(t)} \mathbf{m}_t^{(l)} \right) \right).
\end{equation}
For each source node type $u$, messages are gathered over every relation
$r \in \mathcal{R}(u, \tau(t))$ and over every neighbor
$s \in \mathcal{N}_r(t)$ of $t$ under that relation:
\begin{equation}
\mathbf{m}_{t,u}^{(l)} = \sum_{r \in \mathcal{R}(u,\tau(t))} \sum_{s \in \mathcal{N}_r(t)} \alpha_{str}\, \mathbf{W}_{\mathrm{msg}}^{u}\, \mathbf{h}_s^{(l)}.
\end{equation}
The attention coefficient $\alpha_{str}$ measures the affinity between source
$s$ and target $t$ under relation $r$ via a scaled dot-product of
relation-specific key and query projections:
\begin{equation}
\alpha_{str} = \mathrm{softmax}_{s' \in \mathcal{N}_r(t)} \left( \frac{\big(\mathbf{W}_K^{(r)} \mathbf{h}_s^{(l)}\big)^{\!\top} \mathbf{W}_Q^{(r)} \mathbf{h}_t^{(l)}}{\sqrt{d_k}} \right).
\end{equation}
Here $u \in \mathcal{T}$ denotes the source node type, $\mathcal{N}_r(t)$ the
neighbors of $t$ under relation $r$, $\mathcal{R}(u, \tau(t))$ the relations
from $u$ to $\tau(t)$, $\mathrm{LN}$ LayerNorm,
$\mathbf{W}_{\mathrm{msg}}^{u}$ the source-type message projection,
$\mathbf{W}_Q^{(r)}, \mathbf{W}_K^{(r)}$ the relation-specific query/key
projections, and $\mathbf{W}_{\tau(t)}$ the target-type output projection.
We use $H$ attention heads whose outputs are concatenated. Stacking $L$ layers
yields refined gene node representations $\mathbf{Z}_{gene}^{(L)}$; an MLP
prediction head then maps each $\mathbf{h}_{g,i}^{(L)}$ to the predicted mean
and log-variance. Because spatial adjacency and morphological similarity are
processed through distinct relation-specific projections, the final
representations encapsulate both local microenvironments and long-range
structural cues without entangling their semantics, allowing each prediction
to draw on the appropriate contextual neighborhood.

\begin{table*}[t]
\centering
\label{tab:gene_expression}
\resizebox{\textwidth}{!}{
\setlength{\tabcolsep}{3.5pt}
\begin{tabular}{ccc|ccc|cccccc}
\toprule
& & & \multicolumn{3}{c|}{\textbf{Spot-based Methods}} & \multicolumn{6}{c}{\textbf{Slide-based Methods}} \\
& & & UNI & H0-mini & Stem & GHIST & SpatialEx & STFlow & NH$^2$ST & MERGE & \textbf{OURS} \\ \midrule

\multirow{16}{*}{\rotatebox{90}{\textbf{Spot-level (Patch \& Bin)}}}
& \multirow{4}{*}{Xenium}
& IDC   & $0.572_{.096}$ & $0.586_{.083}$ & $0.493_{.074}$ & $\underline{0.625_{.077}}$ & $0.467_{.093}$ & $0.601_{.075}$ & $0.579_{.089}$ & $0.553_{.067}$ & $\bm{0.668_{.078}}$ \\
& & PAAD  & $0.479_{.093}$ & $0.495_{.057}$ & $0.382_{.086}$ & $\underline{0.539_{.066}}$ & $0.387_{.015}$ & $0.506_{.029}$ & $0.385_{.095}$ & $0.451_{.068}$ & $\bm{0.561_{.074}}$ \\
& & SKCM  & $0.624_{.049}$ & $0.596_{.082}$ & $0.629_{.065}$ & $\bm{0.718_{.053}}$ & $0.627_{.034}$ & $0.636_{.071}$ & $0.580_{.098}$ & $0.618_{.069}$ & $\underline{0.713_{.062}}$ \\
& & LUNG  & $0.552_{.023}$ & $0.549_{.051}$ & $0.495_{.026}$ & $\underline{0.628_{.023}}$ & $0.501_{.014}$ & $\underline{0.628_{.024}}$ & $0.511_{.051}$ & $0.473_{.051}$ & $\bm{0.631_{.018}}$ \\ \cmidrule{2-12}
& \multicolumn{2}{c|}{\textit{Xenium Avg.}} & 0.557 & 0.557 & 0.500 & $\underline{0.628}$ & 0.496 & 0.593 & 0.514 & 0.524 & $\bm{0.643}$ \\ \cmidrule{2-12}

& \multirow{5}{*}{Visium}
& PRAD  & $0.234_{.124}$ & $0.306_{.048}$ & $0.268_{.013}$ & $\bm{0.402_{.004}}$ & $0.307_{.021}$ & $0.376_{.013}$ & $0.294_{.070}$ & $0.275_{.086}$ & $\underline{0.392_{.023}}$ \\
& & COAD  & $0.275_{.026}$ & $0.257_{.061}$ & $0.168_{.093}$ & $\underline{0.365_{.009}}$ & $0.300_{.012}$ & $0.326_{.009}$ & $0.232_{.048}$ & $0.233_{.088}$ & $\bm{0.374_{.016}}$ \\
& & READ  & $0.200_{.036}$ & $0.226_{.046}$ & $0.138_{.044}$ & $0.293_{.014}$ & $0.188_{.035}$ & $\underline{0.311_{.012}}$ & $0.156_{.033}$ & $0.221_{.043}$ & $\bm{0.322_{.027}}$ \\
& & CCRCC & $0.186_{.097}$ & $0.186_{.093}$ & $0.169_{.071}$ & $\underline{0.267_{.087}}$ & $0.252_{.077}$ & $0.251_{.089}$ & $0.184_{.088}$ & $0.215_{.094}$ & $\bm{0.272_{.008}}$ \\
& & LYMPH & $0.258_{.051}$ & $0.263_{.042}$ & $0.170_{.048}$ & $0.312_{.059}$ & $\bm{0.325_{.051}}$ & $0.310_{.055}$ & $0.255_{.048}$ & $0.226_{.069}$ & $\underline{0.313_{.006}}$ \\ \cmidrule{2-12}
& \multicolumn{2}{c|}{\textit{Visium Avg.}} & 0.231 & 0.248 & 0.183 & $\underline{0.328}$ & 0.274 & 0.315 & 0.224 & 0.234 & $\bm{0.335}$ \\ \cmidrule{2-12}

& \multirow{4}{*}{Visium HD}
& Breast  & $0.122_{.077}$ & $0.116_{.071}$ & $0.058_{.069}$ & $0.069_{.044}$ & $0.076_{.045}$ & $\underline{0.178_{.111}}$ & $0.099_{.063}$ & $0.089_{.068}$ & $\bm{0.195_{.090}}$ \\
& & Lung   & $0.431_{.099}$ & $0.442_{.095}$ & $0.343_{.099}$ & $0.348_{.061}$ & $0.343_{.099}$ & $\bm{0.477_{.064}}$ & $0.425_{.085}$ & $0.409_{.086}$ & $\underline{0.465_{.067}}$ \\
& & Colon  & $0.275_{.048}$ & $0.256_{.074}$ & $\underline{0.380_{.285}}$ & $0.271_{.024}$ & $0.348_{.077}$ & $0.381_{.130}$ & $0.366_{.092}$ & $0.366_{.088}$ & $\bm{0.392_{.136}}$ \\
& & Ovary & $0.370_{.135}$ & $0.358_{.130}$ & $0.361_{.008}$ & $0.321_{.030}$ & $0.437_{.029}$ & $0.436_{.130}$ & $\underline{0.511_{.049}}$ & $0.422_{.040}$ & $\bm{0.607_{.066}}$ \\ \cmidrule{2-12}
& \multicolumn{2}{c|}{\textit{Visium HD Avg.}} & 0.300 & 0.293 & 0.286 & 0.252 & 0.301 & $\underline{0.368}$ & 0.350 & 0.322 & $\bm{0.415}$ \\ \midrule\midrule

\multirow{5}{*}{\rotatebox{90}{\textbf{Cell-level}}}
& \multirow{4}{*}{Xenium}
& Breast & $\underline{0.460_{.012}}$ & $0.412_{.010}$ & $0.374_{.001}$ & $0.333_{.107}$ & $0.421_{.012}$ & $0.428_{.006}$ & $0.424_{.007}$ & $0.425_{.005}$ & $\bm{0.473_{.013}}$ \\
& & Skin   & $0.065_{.047}$ & $0.027_{.040}$ & $0.037_{.084}$& $0.131_{.011}$ & $0.220_{.005}$ & $0.212_{.035}$ & $0.188_{.003}$ & $\bm{0.270_{.007}}$ & $\underline{0.231_{.009}}$ \\
& & Colon (M) & $0.494_{.009}$ & $0.505_{.014}$ & $0.515_{.014}$ & $0.383_{.007}$ & $0.518_{.001}$ & $0.486_{.003}$ & $0.495_{.001}$ & $\underline{0.554_{.006}}$ & $\bm{0.583_{.003}}$  \\
& & Colon (H) & $0.163_{.052}$ & $0.161_{.040}$ & $0.145_{.030}$ & $0.178_{.004}$ & $0.254_{.007}$ & $0.228_{.016}$ & $0.217_{.002}$ & $\underline{0.255_{.007}}$ & $\bm{0.298_{.003}}$ \\ \cmidrule{2-12}
& \multicolumn{2}{c|}{\textit{Cell-level Avg.}} & 0.296 & 0.276 & 0.268 & 0.256 & 0.353 & 0.339 & 0.331 & $\underline{0.376}$ & $\bm{0.396}$ \\ \bottomrule
\end{tabular}
}
\caption{The results of gene expression prediction. Datasets are systematically categorized by spatial resolution and sequencing platforms. \textbf{Bold} and \underline{underlined} values indicate the best and second-best results, respectively. Additional MSE and MAE metrics are provided in Appendix.}
\end{table*}

\subsection{Masked Gene Modeling and Uncertainty Loss}
\paragraph{Masked Gene Modeling (MGM).}
During training, we randomly mask a subset of spots and task the model with
reconstructing their expression from the remaining image and gene cues. The
spot mask $\mathbf{m} \in \{0,1\}^N$ is sampled as
$m_i \sim \mathrm{Bernoulli}(\rho(e))$ per epoch. For $m_i = 1$ the gene node
is initialized by the fallback encoder $f_{i \to g}(\mathbf{z}_i)$; for
$m_i = 0$ by $f_{gene}(\mathbf{y}_i)$. To avoid unstable early training,
$\rho$ follows a linear curriculum:
\begin{equation}
\rho(e)=
\begin{cases}
\rho_{\text{start}}, & e \le e_{\text{warm}}, \\[4pt]
\rho_{\text{start}} + (\rho_{\text{end}}-\rho_{\text{start}})\cdot
\dfrac{e-e_{\text{warm}}}{E_{\text{total}}-e_{\text{warm}}}, & e > e_{\text{warm}},
\end{cases}
\end{equation}
with $\rho_{\text{start}} = 0.5$ and $\rho_{\text{end}} = 1$. At test time
$\mathbf{Y}$ is entirely absent, corresponding to the limiting case
$\rho \to 1$; the curriculum anneals training exactly to this regime, and the
co-trained fallback encoder keeps gene-node features in-distribution when
observations vanish.

\paragraph{Uncertainty-Aware Prediction.}
The prediction head outputs both the mean
$\boldsymbol{\mu}_i \in \mathbb{R}^{G}$ and the log-variance
$\mathbf{s}_i = \log \boldsymbol{\sigma}_i^2 \in \mathbb{R}^{G}$,
where $\boldsymbol{\sigma}_i^2$ captures data-dependent (aleatoric)
uncertainty. With MGM, the objective at epoch $e$ is the variance-attenuated
Gaussian NLL over the masked training spots
$\mathcal{M} = \{ i \in \mathcal{S}_{\text{train}} \mid m_i = 1 \}$:
\begin{equation}
\mathcal{L}_{\text{total}}^{(e)}
=
\frac{1}{|\mathcal{M}|}
\sum_{i \in \mathcal{M}}
\frac{1}{2G}
\sum_{g=1}^{G}
\left(
w_g\, e^{-s_{i,g}} \big(\mu_{i,g} - y_{i,g}\big)^2
+
s_{i,g}
\right),
\label{eq:nll}
\end{equation}
where $\mathcal{S}_{\text{train}}$ is the training-spot set and $w_g$ a
per-gene weight computed from the expression variance of gene $g$ on the
training split, normalized by the mean variance across genes and clipped to
$[0.5, 2.0]$ to prevent extreme re-weighting. When MGM is disabled, the same
objective is computed over all training spots. This formulation penalizes the
model less for noisy or ambiguous regions (via higher predicted variance),
preventing overfitting to spatial noise and yielding robust point estimates
alongside error-aware uncertainty maps.


\section{Datasets and Evaluation}
\paragraph{Global Evaluation Protocol.} Across all datasets, performance is measured using PCC between predicted and ground-truth profiles for the top 50 highly variable features (genes, metabolites, or proteins) after $\log 1\mathrm{p}$ normalization \cite{jaume2024hest}. All experiments are executed across three random seeds, reporting the mean and standard deviation.

\paragraph{Spatial Transcriptomics (ST) Datasets.} We employ three ST paradigms:
(1) Standard spot-level prediction: the official HEST-1k benchmark \cite{jaume2024hest}.
(2) High-resolution prediction: we curate 18 Visium HD samples from HEST-1k spanning four cancer types: colon (COAD, 6 samples), lung (LUAD, 5), ovary (SOC, 4), and breast (IDC, 3), with one slide per patient (sample IDs are listed in the Appendix). Both (1) and (2) are evaluated using patient-stratified $k$-fold cross-validation, where $k$ equals the number of patients in each cohort (i.e., leave-one-patient-out).
(3) Cell-level prediction: Xenium datasets, adhering strictly to the predefined splits from the SpatialEx benchmark \cite{liu2026high}.

\paragraph{Multi-Omics Extension Datasets.} We further generalize our framework to other molecular modalities:
(4) Spatial Metabolomics: SMA MALDI-MSI data (FMP-10 matrix) from \cite{vicari2024spatial}, evaluating 3 slides via 3-fold leave-one-mouse-out cross-validation.
(5) Spatial Proteomics: HTAPP-MBC CODEX protein imaging data from \cite{klughammer2024multi}, evaluating 13 patient samples via 13-fold leave-one-patient-out cross-validation.

\paragraph{Baselines and Fair Comparison.} We evaluate against two categories of transcriptomic baselines: spot-based methods (UNI \cite{chen2024towards}, H0-mini \cite{filiot2025distilling}, Stem \cite{zhu2025diffusion}) and slide-based methods (GHIST \cite{fu2025spatial}, SpatialEx \cite{liu2026high}, STFlow \cite{huang2025scalable}, NH$^2$ST \cite{qu2025spatially}, MERGE \cite{ganguly2025merge}), under three standardized settings:
\begin{itemize}
    \item \textbf{Foundation Models} (UNI, H0-mini) are evaluated via PCA-reduced Ridge Regression following the official HEST protocol.
    \item \textbf{Decoupled Architectures} (Stem, SpatialEx, STFlow, NH$^2$ST), which operate on pre-extracted features, uniformly use H0-mini to isolate spatial modeling performance from visual backbone variations.
    \item \textbf{End-to-End Architectures} (GHIST, MERGE), which jointly optimize custom image encoders, retain their official implementations as released.
\end{itemize}

\paragraph{Implementation Details.}
Unless otherwise stated, we use hidden dimension $d = 512$, $H = 4$ attention
heads, $L = 3$ HGT layers, and a 3-layer prediction head. Models are trained
with AdamW (learning rate $10^{-4}$ for graph and prediction modules; weight decay $10^{-4}$; gradient clipping
$1.0$) for $100$ epochs with early stopping (patience $10$) and plateau-based
learning-rate decay. Image patches are augmented with random flips, $90^\circ$
rotations, and color jitter. For large slides, we adopt grid-based training
with a spatial halo ($128$ spots per grid cell, $4$ shifted window positions,
$150\,\mu m$ halo) to bound peak memory. All results are averaged over three
seeds.

\section{Results}
\begin{figure*}[t]
\centering
\includegraphics[width=\textwidth]{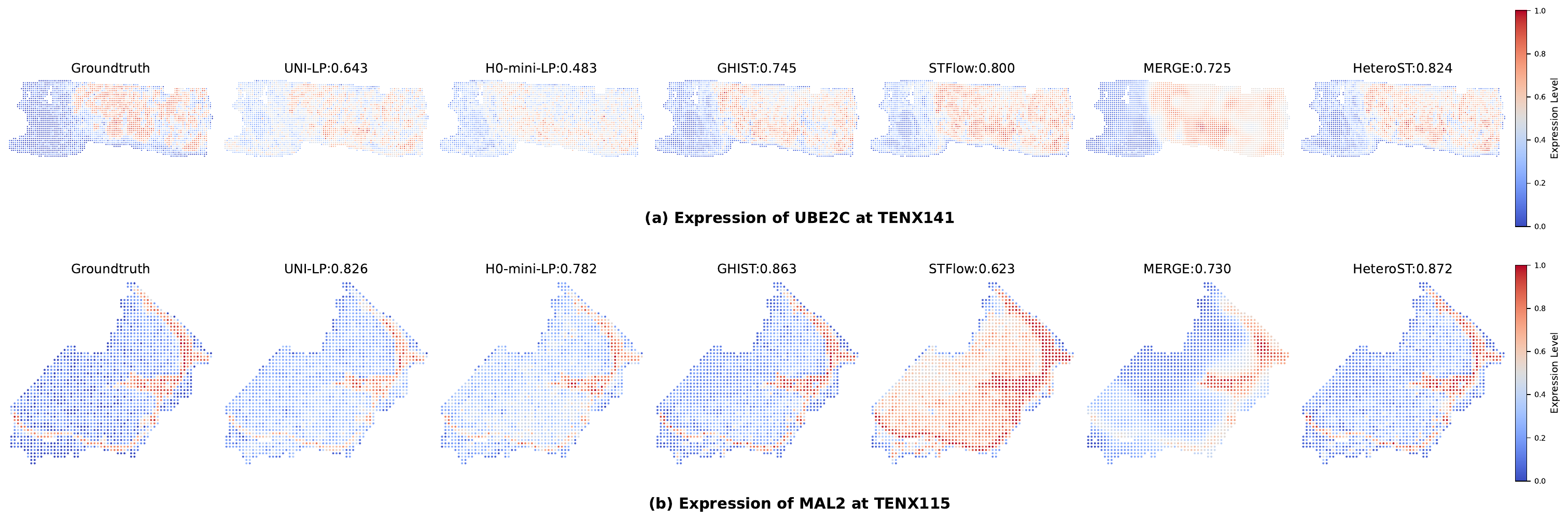}
\caption{Comparison of spatial gene expression predictions across methods. Ground-truth and predicted expression maps for UBE2C at TENX141 (LUAD, top) and MAL2 at TENX115 (SKCM, bottom). PCC scores are shown for each method; HeteroST achieves the closest match to ground truth in both samples.}
\label{fig2}
\end{figure*}

\subsection{Gene Expression Prediction}
HeteroST achieves the best average PCC on all four resolution paradigms (spot-level Xenium/Visium, Visium HD, and cell-level Xenium). At the individual dataset level, it ranks first on 12 of 17 datasets and second on the remaining five, whereas the identity of the runner-up varies across datasets, indicating that HeteroST's advantage is robust and platform-agnostic rather than dataset-specific.

The advantage of HeteroST is most pronounced in high resolution scenarios (Visium HD and cell-level Xenium). While the increase in spatial nodes causes performance degradation for existing GNN-based methods like MERGE, HeteroST maintains stable predictive capability. For instance, on Visium HD Breast, HeteroST achieves a PCC of 0.195 versus MERGE (0.089). These gains indicate that the heterogeneous graph captures tissue-molecular mappings across varying resolutions.

\begin{table}[t]
    \centering
    \label{tab:multi_omics}
    \begin{tabular}{c | c c}
        \toprule
         \multirow{2}{*}{\textbf{Methods}} & \textbf{Metabolomics} & \textbf{Proteomics} \\
         & (Mouse PD) & (69 Regions) \\
        \midrule\midrule
        UNI          & $0.188_{.037}$ & $0.094_{.090}$ \\
        H0-mini      & $0.147_{.047}$ & $0.063_{.064}$ \\
        STFlow       & $0.233_{.070}$ & $0.204_{.098}$ \\
        MERGE        & $0.155_{.079}$ & $0.120_{.100}$ \\
        \midrule
        \textbf{OURS} & $\bm{0.244_{.066}}$ & $\bm{0.242_{.066}}$ \\
        \bottomrule
    \end{tabular}
        \caption{Performance extension to multi-omics datasets.}

\end{table}

\subsection{Extension to Spatial Multi-Omics}
Most histology-to-omics models focus exclusively on spatial transcriptomics. We extend HeteroST to predict spatial metabolomics and proteomics, testing whether a single architecture transfers across molecular modalities.

HeteroST achieves a PCC of 0.244 and 0.242 on the metabolomics and
proteomics benchmarks, respectively. In contrast, spot-based foundation models
degrade severely outside the transcriptomic setting, dropping to near-zero
correlations on proteomics (0.094 for UNI and 0.063 for H0-mini), while the
strongest slide-based baselines also lose ground (STFlow: 0.233 and 0.204;
MERGE: 0.155 and 0.120).

This gap suggests that HeteroST captures a modality-agnostic mapping between tissue morphology and molecular profiles, rather than overfitting to RNA abundance, and supports multi-omic spatial landscape inference from standard H\&E images with a unified architecture.

\begin{table}[h]
\centering
\setlength{\tabcolsep}{8pt}
\begin{tabular}{l | cc}
\toprule
 & \textbf{UNI} & \textbf{H0-mini} \\
\midrule\midrule

w/o Gene Branch        & $0.343_{.007}$ & $0.350_{.013}$ \\
w/o Uncertainty Loss   & $0.347_{.007}$ & $0.359_{.008}$ \\
w/o MGM                & $0.346_{.014}$ & $0.358_{.015}$ \\ \midrule

w/o Graph Edge         & $0.355_{.010}$ & $0.359_{.014}$ \\
\quad w/o Spatial Edge & $0.343_{.012}$ & $0.347_{.004}$ \\
\quad w/o Morph Edge   & $0.348_{.012}$ & $0.347_{.005}$ \\ \midrule

\textbf{HeteroST (Full)} & $\bm{0.362_{.008}}$ & $\bm{0.374_{.016}}$ \\
\bottomrule
\end{tabular}
\caption{Ablation study on HeteroST evaluated on the Visium COAD dataset. We evaluate the impact of different modules and graph edge constructions across two visual encoders.}
\label{ablation}
\end{table}

\subsection{Ablation Studies}
\textbf{Efficacy of Core Components.} Table~\ref{ablation} ablates HeteroST's core components across two visual encoders, yielding three observations.
(1) Disabling Masked Gene Modeling (w/o MGM) or the gene branch yields
consistent performance drops (e.g., PCC $0.374 \rightarrow 0.358$ and
$0.362 \rightarrow 0.343$ under H0-mini and UNI, respectively), supporting
the role of intra-graph co-expression regularization.
(2) Removing all graph connections (w/o Graph Edge) degrades HeteroST into an
isolated spot predictor. Interestingly, relying on a single edge type
often performs even worse (e.g., using only spatial edges drops the UNI PCC to
$0.343$, below the $0.355$ no-edge baseline), suggesting that spatial-only
edges over-smooth at complex boundaries while morphological-only edges
aggregate unanchored long-range noise; the heterogeneous topology balances
both relations and performs best overall.
(3) Ablating the uncertainty loss (w/o Uncertainty Loss) reduces the Gaussian likelihood to a plain MSE objective: the variance term is no longer supervised and collapses to a constant. This slightly degrades predictive accuracy (UNI PCC $0.362 \rightarrow 0.347$; H0-mini PCC $0.374 \rightarrow 0.359$), indicating that variance-aware training provides a useful auxiliary signal rather than a mere reparameterization of MSE.

\paragraph{Effect of Pathology Foundation Models.} To evaluate backbone compatibility, we benchmark HeteroST with two pre-trained foundation models (UNI, H0-mini; Figure~\ref{fig2} and Table~\ref{ablation}). HeteroST improves over the corresponding spot-prediction baseline under either encoder: with UNI, the full framework achieves a PCC of 0.362, a 31.6\% relative improvement over the direct UNI baseline (0.275). This suggests that the gains stem from the heterogeneous graph architecture and contextual regularization rather than from the expressiveness of a particular visual backbone.
\subsection{Uncertainty Analysis}\label{sec:uncertainty}
Unlike conventional models that yield deterministic point estimates, HeteroST's Gaussian likelihood formulation inherently quantifies predictive uncertainty. We validate these estimates through sparsification: ranking spot/cell--gene pairs by their predicted uncertainty and measuring how the error of the retained set changes as the most uncertain predictions are removed.

\begin{figure}[h]
    \centering
    \includegraphics[width=\linewidth]{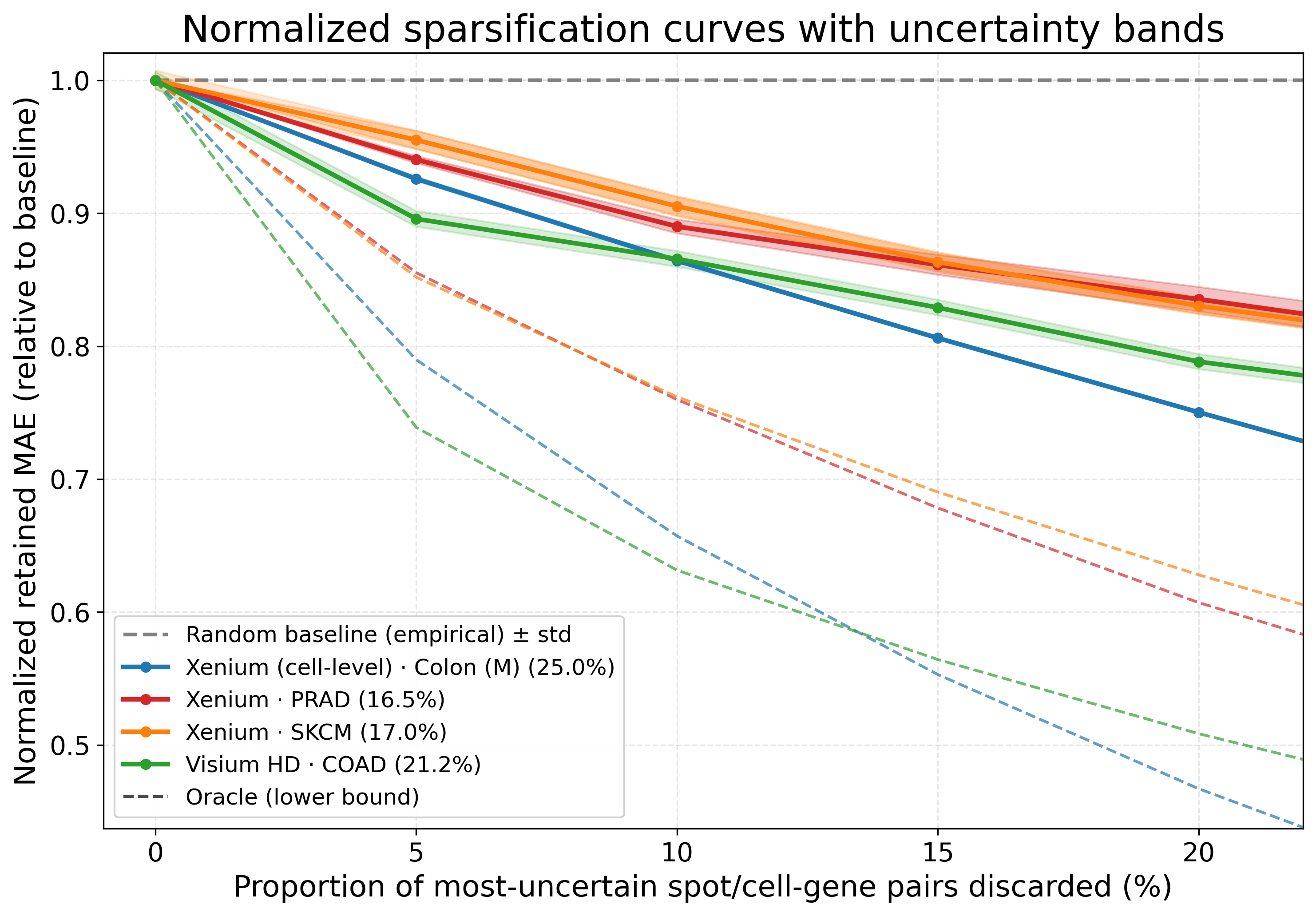}
    \caption{Sparsification curves on four ST datasets. Discarding the most uncertain spot/cell--gene pairs reduces retained MAE (solid lines) compared with random discarding (gray); dashed lines show the oracle lower bound. At 20\% discard, MAE drops by 16.5--24.8\%.}
    \label{fig:unc_calib}
\end{figure}

\textbf{First}, a useful uncertainty estimate should rank predictions by their actual error. As shown in Figure~\ref{fig:unc_calib}, HeteroST's uncertainty ordering consistently outperforms the random baseline across all four datasets: discarding the most uncertain pairs lowers the retained MAE monotonically, whereas random discarding leaves the error essentially unchanged. At the 20\% discard level, the retained MAE drops by 16.5--25.0\% depending on the dataset, with the largest improvement on the high-resolution Xenium (cell-level) Colon sample. While the curves remain above the oracle lower bound, which indicats room for further refinement, they are substantially closer to oracle than to random, showing that HeteroST assigns high uncertainty primarily to genuinely hard-to-predict pairs.
\begin{figure}[h]
    \centering
    \includegraphics[width=\linewidth]{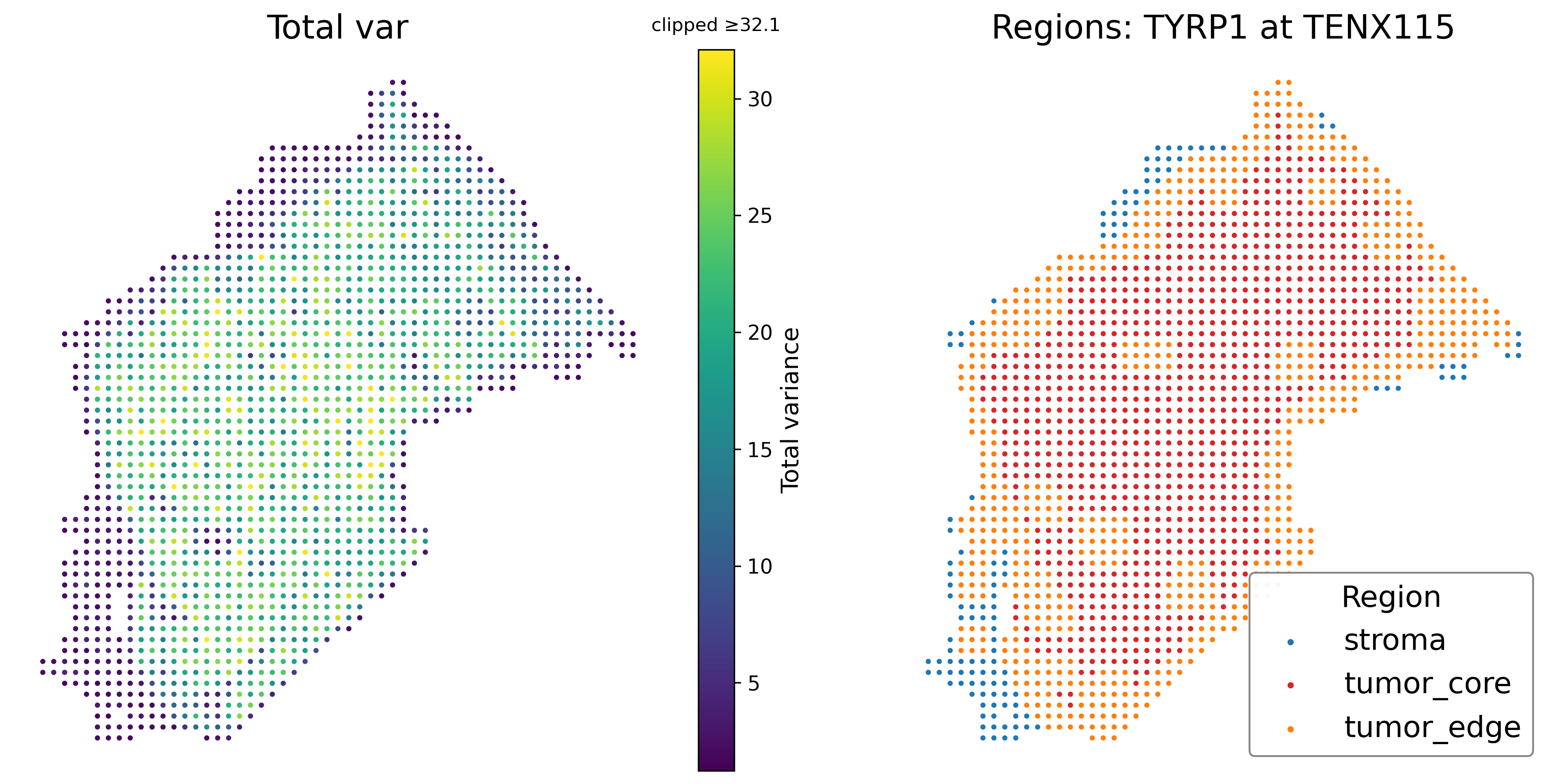}
    \caption{Spatial uncertainty maps align with tissue morphology, with higher aleatoric variance in Tumor Core and Tumor Edge than in Stroma.}
    \label{fig:unc_spatial}
\end{figure}
\textbf{Second}, we examine the biological and spatial interpretability of the uncertainty. The genes with the highest predictive uncertainty, such as the melanoma biomarker \textit{TYRP1} \cite{gilot2017non}, exhibit highly
non-uniform, patchy spatial distributions.
Mapping the uncertainty back to WSI coordinates
(Figure~\ref{fig:unc_spatial}), we stratify spots into Stroma, Tumor Edge,
and Tumor Core regions. Briefly, CellViT++ \cite{hörst2025cellvitenergyefficientadaptivecell} segmentation gives cell-level class labels and geometries; we assign each Visium spot the majority cell
class among nuclei within a fixed radius around the spot center. Spots
dominated by neoplastic cells are labeled Tumor Core, and all others Stroma.
Finally, spots within 1.5 spot-spacings of a Tumor Core--Stroma boundary are
reclassified as Tumor Edge. This spatial uncertainty pattern replicates
across platforms and cancer types: the mean total variance is consistently
lowest in the morphologically uniform stroma and progressively higher at the
tumor edge and tumor core (Xenium SKCM TENX115: $0.541 \rightarrow 1.217 \rightarrow 1.492$;
Visium ccRCC INT23: $1.092 \rightarrow 1.280 \rightarrow 1.436$;
Visium HD IDC TENX161: $0.540 \rightarrow 0.681 \rightarrow 0.733$), consistent with the
well-established heterogeneity of tumor microenvironments
\cite{mcgranahan2015biological}.

\section{Conclusion}
We presented HeteroST, an uncertainty-aware heterogeneous graph framework that predicts spatial omics profiles from routine histology. By disentangling spatial adjacency from morphological similarity in a relation-typed graph, regularizing gene co-expression via Masked Gene Modeling, and optimizing a variance-attenuated Gaussian likelihood, HeteroST achieves the best average PCC across four resolution paradigms and extends to spatial metabolomics and proteomics. Its uncertainty estimates correlate with empirical prediction errors and highlight heterogeneous tumor regions, providing a practical confidence signal for spatial omics inference and downstream clinical analysis.

\bibliography{aaai2027}


\end{document}